\documentclass[runningheads]{llncs}
\usepackage[T1]{fontenc}
\usepackage{graphicx}
\usepackage{amsmath,amssymb}
\usepackage{booktabs}
\usepackage{tikz}
\usepackage{hyperref}
\usepackage{float}
\hypersetup{colorlinks=true,linkcolor=black,citecolor=black,urlcolor=black}

\newcommand{\hoff}{$H$-off}
\newcommand{\Lpre}{L_{\mathrm{pre}}}
\newcommand{\Lpost}{L_{\mathrm{post}}}

\newcommand{\vect}[1]{\mathbf{#1}}   
\newcommand{\mat}[1]{\mathbf{#1}}    
\begin{document}

\title{Clocked HRM: A Two-Timescale Hierarchical Reasoning Model}
\titlerunning{\ }

\author{Y. Issa \and A. Makpyr \and N. Bakytzhan \and A. Isagali \and A. Baikurazov \and M. Aldabergenov \and S. Kali \and M. Makpyr}
\authorrunning{\ }
\institute{Ito Labs \\
\email{info@itolabs.com}}
\maketitle

\begin{abstract}
Language-model agents spend much of their time re-reading long, growing conversations. Serving them well requires three properties at once: decoding speed close to a dense Transformer, compatibility with prefix caching, and a compact summary of the past. We present Clocked HRM, the architecture behind Theia Eos. Clocked HRM splits the fast path into two stages with different views of the context: a first stage that reads the whole document with full attention, and a second stage that sees only a local window plus one final global layer. The stages are connected by a slow recurrent module with a fixed-size state, updated at clock ticks and at boundary tokens such as line breaks and role and tool-call markers, an idea inspired by the hierarchy of timescales in the cerebral cortex. This information barrier turns the slow module from an ignored component into a load-bearing one (disabling it increases the loss by 1.1--1.7 nats at the small scale and by 1.9 nats at 0.5B). In a single comparison at 0.5B parameters, Clocked HRM (with 5\% more parameters than the baseline) improves on a dense Transformer by 0.005 bits per byte (about 0.7\%) on multilingual text and code at equal training tokens, at the cost of 13\% lower training throughput; at equal training time the dense model remains ahead. A trained checkpoint decodes at about 445 tokens/s with a 10k-token context on a single H100 GPU and works with prefix caching (97.7\% cache hit rate on agent traces, time to first token reduced from 133 to 68 ms for a 13.6k-token prompt).
\end{abstract}

\section{Introduction}

Every step of an AI agent re-reads everything that came before: the user's request, the tool outputs, the plan so far. As conversations grow, this re-reading, not the thinking, becomes the dominant cost. Such applications require three simultaneous properties: generation speeds comparable to those of a dense transformer; compatibility with prefix caching, ensuring that the conversation history is not recomputed at every step; and the ability to maintain a compact summary of the preceding context. The Hierarchical Reasoning Model (HRM) \cite{wang2025hrm} has demonstrated that partitioning computation into fast and slow levels is a promising approach; however, its open-text variant, HRM-Text-1B \cite{wang2026hrmtext}, applies a large number of sequential layers to each token and does not support a prefix cache. Consequently, within agentic loops, it is shown to be 7-15 times slower than a dense model of comparable size.

Our approach posits that the hierarchy should be structured across time rather than depth. This is inspired by the multiscale organization of the cerebral cortex: regions along the cortical hierarchy accumulate information over increasingly long temporal windows \cite{hasson2008hierarchy,lerner2011topographic}, with intrinsic timescales of neuronal activity expanding from sensory areas to the prefrontal cortex \cite{murray2014hierarchy} (Fig.~\ref{fig:photo}).

In Clocked HRM, the fast-level component is divided into two parts with differing context visibility. The first part has access to the entire document, while the second is restricted to a local window. The representations built by the first part reach the second only through a slow, recurrent module, denoted $H$, which maintains a fixed-size state and provides a read-out vector at every position. This state is updated at fixed clock ticks and at boundary tokens: line breaks and, in the full-scale model, also sentence and clause punctuation and role and tool-call markers (Fig.~\ref{fig:arch}). We study the architecture in controlled comparisons with a dense Transformer and also report the full-scale model trained with it, Theia Eos.

\section{Related Work}

\subsection{Hierarchical and Hybrid Architectures}

HRM \cite{wang2025hrm} employs two recurrent modules operating at different temporal scales, along with multiple passes across the model's depth. While we retain the concept of dual temporal scales, we shift the hierarchy from the dimension of depth to the dimension of time.

\paragraph{Local attention and recurrence.} Samba \cite{ren2025samba}, Griffin \cite{de2024griffin}, and Hymba \cite{dong2025hymba} combine local windowed attention with a recurrent state that carries information beyond the attention window. Local attention also forms the basis of Longformer \cite{beltagy2020longformer}. These architectures share two key components with ours: a local attention window and a fixed-size recurrent state.

In Samba, Mamba \cite{gu2023mamba}, sliding-window attention, and Multi-Layer Perceptron (MLP) layers are interleaved throughout the network depth, with the recurrent state updated at every token and no full attention mechanism. Griffin interleaves recurrent blocks with local attention layers. In Hymba, attention heads and state space model (SSM) heads operate in parallel within the same layer, while full attention is retained in the first, middle, and final layers.

The key distinction lies in the architectural organization. In our architecture, the fast level is divided into a full-attention stage and a predominantly local-attention stage. Representations constructed by the first stage reach the second stage exclusively through the slow module (its state and its read-out), although the final layer of the second stage employs global attention. Furthermore, the recurrent state is updated at designated clock ticks and boundary tokens rather than at every token. In Samba, Griffin, and Hymba, recurrent and windowed attention pathways are distributed throughout the network depth, representations are not constrained to pass through a single limited-capacity channel, and recurrent states are updated at every token. The layers of $H$ belong to the same selective state-space family as the Mamba layers used in Samba \cite{gu2023mamba,dao2024transformers}; what differs is that the state is written only at clock ticks and that the input of $H$ is the output of a full-attention stage behind an information barrier.

The individual components of our architecture are not novel in isolation: local attention windows, recurrent states, clocked updates \cite{koutnik2014clockwork}, and two temporal timescales \cite{wang2025hrm}. Rather, the distinguishing feature of our approach lies in the specific organization of these components.
\paragraph{Fast and slow streams.} Temporal Latent Bottleneck \cite{didolkar2022tlb} combines a fast stream that processes short chunks of the sequence with a slow recurrent stream that is updated at a coarser timescale, and lets the two exchange information. Hierarchical multiscale recurrent networks~\cite{chung2016hierarchical} already separate fast and slow timescales, but they learn when the slow layer updates from the data, whereas our slow module follows a fixed clock together with boundary tokens. Block-Recurrent Transformers \cite{hutchins2022block} apply a transformer layer recurrently over blocks of tokens and carry a recurrent state between blocks. Our design differs in three respects: the slow module is a selective state-space model whose state is written at clock ticks and at boundary tokens rather than at every block boundary; the first fast stage reads the whole document with full attention, so the bottleneck sits between two fast stages instead of between a chunk and its past; and an auxiliary objective on the first stage is used to make it provide an informative input to the slow module.

\paragraph{Clocked updates.} Clockwork RNN \cite{koutnik2014clockwork} partitions the hidden state into modules that operate at different update periods. We adopt a similar principle, extending periodic updates with event-driven state updates.

\subsection{Neurobiological Foundations}

\begin{figure}[htbp]
\centering
\includegraphics[width=0.8\textwidth]{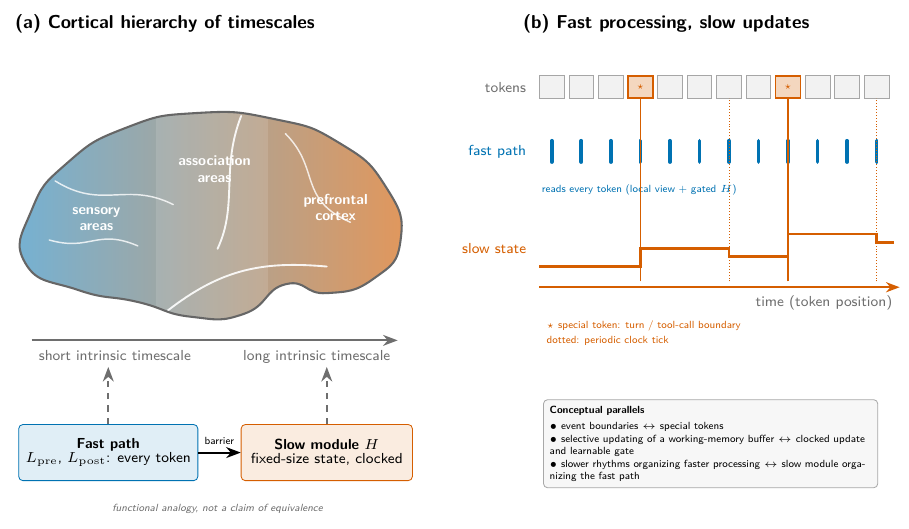}
\caption{Conceptual link between the cortical hierarchy of timescales and Clocked HRM.
(a) Intrinsic timescales grow from sensory through association to prefrontal areas
\cite{hasson2008hierarchy,lerner2011topographic,murray2014hierarchy}. We interpret the fast path as a functional analogue of areas operating over
short windows, and the slow module H as an analogue of areas operating over long
timescales. (b) The fast path processes every token, whereas the slow state changes
only at clock ticks and at boundary tokens (line breaks, punctuation, role and call markers), which
parallels event boundaries \cite{baldassano2017discovering}, selective updating of a working-memory buffer \cite{oreilly2006making}, and
slower rhythms organizing faster processing \cite{lisman2013thetagamma}. The brain is a schematic drawing, not
an anatomical reconstruction. The correspondence is an analogy used to motivate the
design, not a claim that the model reproduces cortical computation.}
\label{fig:photo}
\end{figure}

\paragraph{Hierarchy of temporal timescales.} Cortical areas differ in the duration of the temporal windows over which they integrate information. Early sensory areas respond to short segments of a stimulus, whereas higher-order areas integrate information over longer intervals \cite{hasson2008hierarchy,lerner2011topographic}. Similarly, intrinsic neuronal timescales in nonhuman primates increase along the cortical hierarchy, from sensory to association and prefrontal areas \cite{murray2014hierarchy}. Intrinsic timescales also vary across neurons within the same cortical area. In the lateral prefrontal cortex of macaques, shorter timescales are associated with early stimulus encoding, whereas longer timescales support sustained representations during the delay period \cite{wasmuht2018intrinsic,cavanagh2018reconciling}. We interpret the fast level as a functional analogue of cortical areas operating over short temporal windows and the slow module as an analogue of areas operating over longer timescales (Fig.~\ref{fig:photo}).
\paragraph{Working memory and selective updating.} Working memory maintains information in a limited-capacity buffer \cite{baddeley1974working,baddeley2000episodic}, while gating mechanisms involving the prefrontal cortex and basal ganglia regulate when its contents are updated and when they are maintained \cite{oreilly2006making}. The slow module, characterized by a fixed-size state that is updated only at designated clock ticks and boundary tokens, together with a learnable gate controlling how much of its output enters the fast path, is functionally analogous to such a buffer.

\paragraph{Event boundaries and neural oscillations.} The brain segments continuous perceptual input into discrete events. Cortical areas at different levels of the hierarchy transition between stable activity patterns at event boundaries, with higher-order areas representing events over longer timescales \cite{baldassano2017discovering}. Boundary tokens (line breaks and, in the full-scale model, sentence and clause punctuation and role and tool-call markers) play a loosely similar role in our architecture, although they are defined by token type and not learned. The theta--gamma neural coding framework, in which slower oscillations organize faster neural processes \cite{lisman2013thetagamma}, provides a conceptual parallel to the temporal organization of fast computations by the slow module. Further details are provided in Appendix~\ref{app:neuro}.

\section{Methods}

\subsection{Overview}

\begin{figure}[htbp]
\centering
\includegraphics[width=\textwidth]{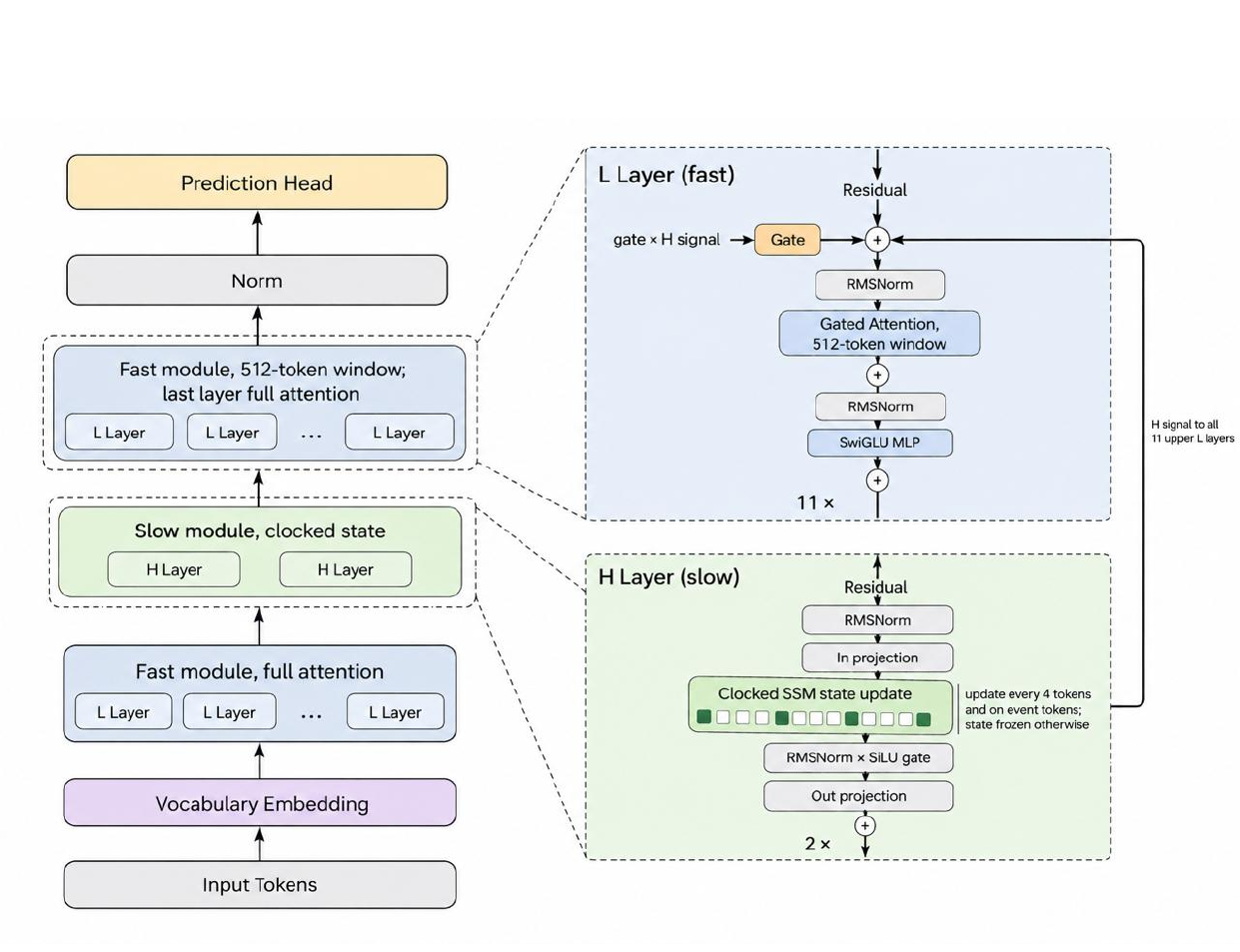}
\caption{General architectural scheme of Clocked HRM. Tokens are converted into embeddings and pass through the first part of the fast-path layers ($\Lpre$) using full attention. Its output is fed into a slow, clocked module $H$, whose state is updated only at specific clock steps and on boundary tokens. The output of $H$ is passed through a learnable gate into the layers of the second part of the fast path ($\Lpost$), which use a local attention window (the last layer uses full attention); this is followed by normalization and a next-token prediction head. The structure of a layer in the fast path (top) and the slow path (bottom) is shown on the right.}
\label{fig:arch}
\end{figure}

The fast sequence-processing layer is divided into two parts with differing context visibility. They are connected via a slow recurrent module, $H$, which maintains a fixed-size state. The fast layer processes every token, while module $H$ is updated only at specific time steps and on boundary tokens. An auxiliary objective, active only during training, compels the first part to generate an informative representation for $H$ (Fig.~\ref{fig:arch}). Let $x_1,\dots,x_T$ be the input sequence of length $T$, and let $\vect{e}_t \in \mathbb{R}^{d}$ be the embedding of token $x_t$, where $d$ is the model width.

\subsection{Two-Part Fast Layer}
\label{sec:two}

A fast layer consists of two sequential parts, $\Lpre$ and $\Lpost$, which differ in terms of which portion of the context they can see.

\emph{Part~1} ($\Lpre$) employs full causal attention within the document:
\begin{equation}
M^{(1)}_{ij} = \mathbb{I}\,[\,j \le i\,].
\end{equation}
It constructs a representation
\begin{equation}
\vect{u}_t = \mathrm{RMSNorm}\big(\Lpre(\vect{e}_1,\dots,\vect{e}_t)\big) \in \mathbb{R}^{d}
\end{equation}
that accounts for the entire preceding document context; $\mathrm{RMSNorm}$ denotes root-mean-square normalization \cite{zhang2019rmsnorm}.

\emph{Part~2} ($\Lpost$) employs local causal attention with a window of size $w$:
\begin{equation}
M^{(2)}_{ij} = \mathbb{I}\,[\,i - w < j \le i\,].
\end{equation}
Its inputs are the token embeddings $\vect{e}_t$ and the output of the slow module $\vect{h}_t$ (Section~\ref{sec:transfer}). The hidden states of $\Lpre$ are not passed directly to $\Lpost$. The final layer of $\Lpost$ employs full causal attention over the entire document but operates on $\Lpost$'s own representations, derived from the token embeddings, the output of $H$, and the preceding local attention layers, rather than on the hidden states of $\Lpre$.

Thus, the representations constructed by the first stage can reach the second stage only through the slow module (through its state and, for the current token, through its read-out; Section~\ref{sec:slow}). We refer to this architectural constraint as an \emph{information barrier}. Importantly, the barrier applies specifically to the output of $\Lpre$: the final global attention layer of $\Lpost$ provides the second stage with direct access to tokens beyond the local attention window, but through its own representations rather than the deeply processed representations of the first stage. The barrier therefore restricts the form of the information (a fixed-size state and one read-out vector per position) rather than its amount: since the read-out $\vect{h}_{t'}$ at earlier positions $t'$ inside the local window depends on $\vect{u}_{t'}$, the second stage can also see features of $\Lpre$ at those positions, but only through $H$.

\subsection{Clocked Slow Module}
\label{sec:slow}

The slow module $H$ is a stack of $J$ selective state-space layers \cite{gu2023mamba,dao2024transformers}. Its state $s_k$ consists of one matrix $\mat{S}^{(j)} \in \mathbb{R}^{d \times n}$ per layer ($n$ is the state size), so its size does not depend on the document length. The clock ticks are
\begin{equation}
\mathcal{T} = \{\, t : t \equiv 0 \pmod P \,\} \cup \mathcal{E},
\end{equation}
where $P$ is the clock period and $\mathcal{E}$ is the set of positions of boundary tokens: a separator token and line breaks in the controlled experiments and, in the full-scale model, also sentence and clause punctuation and role and tool-call markers (Table~\ref{tab:arch}). Layer $j$ receives the input $\vect{v}_t^{(j-1)}$, with $\vect{v}_t^{(0)} = \vect{u}_t$. A learned projection of its normalized input yields $\vect{x}_t, \boldsymbol{\gamma}_t \in \mathbb{R}^{d}$, $\vect{b}_t, \vect{c}_t \in \mathbb{R}^{n}$ and step sizes $\boldsymbol{\delta}_t \in \mathbb{R}^{m}$ (one per head; $m$ is the number of heads). The step size is switched on by the clock:
\begin{equation}
\boldsymbol{\Delta}_t = \mathrm{softplus}(\boldsymbol{\delta}_t + \boldsymbol{\beta})\;\mathbb{I}\,[\,t \in \mathcal{T}\,],
\end{equation}
and the state evolves as
\begin{equation}
\mat{S}_t^{(j)} = \mathrm{diag}\big(\exp(-\mathrm{rep}(\vect{a}\odot\boldsymbol{\Delta}_t))\big)\,\mat{S}_{t-1}^{(j)} + \big(\mathrm{rep}(\boldsymbol{\Delta}_t) \odot \vect{x}_t\big)\,\vect{b}_t^{\top},
\end{equation}
where $\vect{a} \in \mathbb{R}^{m}_{>0}$ is a learned decay rate, $\boldsymbol{\beta} \in \mathbb{R}^{m}$ is a learned bias, and $\mathrm{rep}:\mathbb{R}^{m}\to\mathbb{R}^{d}$ repeats the value of each head over its $d/m$ channels, so that decay and step size are shared by the channels of a head. For brevity we omit the layer index $j$ on $\vect{x}_t, \boldsymbol{\gamma}_t, \vect{b}_t, \vect{c}_t, \boldsymbol{\delta}_t, \boldsymbol{\Delta}_t$. Between ticks $\boldsymbol{\Delta}_t = \vect{0}$, so $\mat{S}_t^{(j)} = \mat{S}_{t-1}^{(j)}$ and the state remains unchanged. The state is reset to zero at the start of every document. The layer reads its state at every position:
\begin{equation}
\vect{o}_t^{(j)} = \mat{W}_o^{(j)}\big(\mathrm{RMSNorm}(\mat{S}_t^{(j)}\vect{c}_t) \odot \mathrm{SiLU}(\boldsymbol{\gamma}_t)\big), \qquad \vect{v}_t^{(j)} = \vect{v}_t^{(j-1)} + \vect{o}_t^{(j)},
\end{equation}
where $\mat{W}_o^{(j)} \in \mathbb{R}^{d \times d}$, and the module output is $\vect{h}_t = \sum_{j=1}^{J} \vect{o}_t^{(j)}$.

Abstractly, let $t_1 < t_2 < \dots$ be the elements of $\mathcal{T}$ and $t_0 = 0$; let $s_k = (\mat{S}^{(j)}_{t_k})_{j=1}^{J}$ be the state after the $k$-th tick $t_k$, with $s_0 = \mathbf{0}$ the zero state at the start of a document, and let $\mathcal{S}_H$ denote the (fixed-size) state space. Then
\begin{equation}
s_k = f(s_{k-1}, \vect{u}_{t_k}), \qquad
\vect{h}_t = o\big(s_{k(t)}, \vect{u}_t\big), \qquad k(t) = \max\{k \ge 0 : t_k \le t\},
\end{equation}
with $f: \mathcal{S}_H \times \mathbb{R}^{d} \to \mathcal{S}_H$ and $o: \mathcal{S}_H \times \mathbb{R}^{d} \to \mathbb{R}^{d}$. The state summarizes the preceding context and is written only at clock ticks, whereas the read-out is conditioned on the current token representation $\vect{u}_t$. Since $k(t)$ depends only on positions up to $t$, causality is preserved, and the placement of clock ticks is determined by the sequence itself.
\subsection{Transfer from $H$ to the Second Part}
\label{sec:transfer}

Before each layer $\ell$ of $\Lpost$, the output of the slow module is added to the residual stream $\vect{z}_t^{(\ell)} \in \mathbb{R}^{d}$ through a learned projection and a learned scalar gate (Fig.~\ref{fig:arch}):
\begin{equation}
\vect{z}_t^{(\ell)} \leftarrow \vect{z}_t^{(\ell)} + \tanh(\alpha_\ell)\,\mat{W}_\ell\,\vect{h}_t,
\end{equation}
where $\mat{W}_\ell \in \mathbb{R}^{d \times d}$ and $\alpha_\ell$ is a learnable scalar (initialized so that $\tanh(\alpha_\ell)\approx 0.1$). The first layer of $\Lpost$ takes the token embeddings $\vect{e}_t$ as input. The output $\vect{h}_t$ is read at every token position, whereas the state of $H$ is updated only at clock ticks: the first stage writes a summary of the context intermittently, while the second stage reads it continuously.

\subsection{Auxiliary Objective}

During training only, an auxiliary language-modeling head is attached to the output of $\Lpre$. Both heads predict the next token and share the same output projection $\mat{W}_{\mathrm{out}} \in \mathbb{R}^{V \times d}$ ($V$ is the vocabulary size), so the auxiliary head adds no parameters. Let $\vect{r}_t \in \mathbb{R}^{d}$ be the final hidden state of the fast path and $\vect{u}_t$ the output of $\Lpre$ from Eq.~(2). The next-token distributions are
\begin{equation}
p_t = \mathrm{softmax}(\mat{W}_{\mathrm{out}}\,\vect{r}_t), \qquad
p_t^{\mathrm{aux}} = \mathrm{softmax}(\mat{W}_{\mathrm{out}}\,\vect{u}_t).
\end{equation}
Let $\mathcal{B}$ be a training batch, $m_t \in \{0,1\}$ mark supervised positions (all tokens of raw text, and only answer tokens of question--answer tasks), and $N = \sum_{t\in\mathcal{B}} m_t$. With $\mathrm{nll}_t = -\log p_t(x_{t+1})$ and $\mathrm{nll}_t^{\mathrm{aux}} = -\log p_t^{\mathrm{aux}}(x_{t+1})$,
\begin{equation}
\mathcal{L}_{\mathrm{LM}} = \frac{1}{N}\sum_{t\in\mathcal{B}} m_t\,\mathrm{nll}_t, \qquad
\mathcal{L}_{\mathrm{aux}} = \frac{1}{N}\sum_{t\in\mathcal{B}} m_t\,\mathrm{nll}_t^{\mathrm{aux}},
\end{equation}
and the total loss is $\mathcal{L} = \mathcal{L}_{\mathrm{LM}} + \lambda\,\mathcal{L}_{\mathrm{aux}}$ with a constant weight $\lambda$. At inference time the auxiliary head is not used and incurs no additional computational cost.

\section{Experimental Setup}

\paragraph{Training objective.} Documents are packed into fixed-length sequences; attention never crosses a document boundary, positions restart at every document, and the state of $H$ is reset. The model is trained with causal next-token prediction: all tokens of raw text are supervised, whereas on question--answer data only the answer tokens are. We use the causal formulation because, on raw text, it outperformed a formulation with a bidirectional prefix by 0.035--0.044 bpb (approximately 3--6\%).

\paragraph{Base models.} As our primary baseline, we use a dense causal transformer of comparable size, trained using the same recipe, on the same data, and for the same number of tokens. To gauge agentic performance speed, we also include comparisons with the open-weights model HRM-Text-1B \cite{wang2026hrmtext} and the dense models Qwen2.5-1.5B and Qwen3-1.7B.

\paragraph{Data.} In all controlled experiments, we use the same data mixture, consisting of multilingual text (Kazakh, Russian, and English), permissively licensed code, and a collection of question--answer tasks (by share of tokens: tasks 25\%, English 25\%, code 20\%, Russian 15\%, Kazakh 15\%). The task data come from the public HRM-Text task collection (ODC-By); about 6.5\% of its tasks originate from sources with non-commercial terms, and a further 4\% were flagged in our licence audit. These data were used only in the controlled comparisons, not in the pre-training of Theia Eos. The tokenizer used in these experiments is a BPE tokenizer with a 32k vocabulary, smaller than that of the subsequently trained full-scale model, and the context length is 2048 tokens. The data of the full-scale model are described in Section~\ref{sec:fullscale}.

\paragraph{Models and hyperparameters.} We use two scales for the controlled comparisons: a small model and a 0.5B model. At the small scale the dense baseline has 234M parameters (167M without embeddings) and Clocked HRM 247M (5.5\% more in total, 7.7\% more without embeddings); at 0.5B the numbers are 523M and 550M (5.1\% and 6.1\% more). The dense baseline and Clocked HRM use the same attention block, including an element-wise sigmoid output gate. Beyond the slow module and its injections, they differ in the auxiliary head (weight 0.3, training only) and in about 5\% more parameters for Clocked HRM. All models within a comparison share the training recipe. Training and evaluation of the controlled experiments used bf16 autocast with fp32 weights; the loss and the state-space scan in the slow module were computed in fp32. Architecture and optimization hyperparameters of all models are listed in Appendix~\ref{app:hparams} (Tables~\ref{tab:arch} and~\ref{tab:hparams}); the training stages of the full-scale model are summarized in Table~\ref{tab:stages}.

\paragraph{Metrics.} We evaluate performance on multilingual text and code using bits per byte (bpb; lower is better), computed on the second half of each held-out document with the first half provided as context. This metric is independent of the tokenizer, enabling comparisons across languages. Performance on the task dataset is measured by the loss over answer tokens, expressed in nats per token. The contribution of the slow module is assessed using the \hoff{} metric: the slow module is disabled during evaluation of the trained model by setting its output $\vect{h}_t$ to zero, and the resulting increase in loss is measured.

\paragraph{Experimental protocol.} Comparisons are conducted under two separate conditions: an equal number of training tokens and an equal training time on a single NVIDIA A100 80\,GB GPU. Final results are reported using an exponential moving average (EMA) of the model weights. Run-to-run variability is estimated from repeated runs with different random seeds (two pairs of runs at the small scale and one pair of dense runs at 0.5B). At the small scale, this variability ranges from 0.004 to 0.006 nats per token on the task dataset and is approximately 0.003 bpb on multilingual text. 
Differences within these ranges are not interpreted as meaningful. These estimates rest on very few runs and are themselves uncertain (Section~\ref{sec:scale05}). At the small scale, \hoff{} is measured on the final weights of each 2-hour run (0.47--0.62B tokens, depending on the run), whereas the quality comparisons at equal tokens use 0.41B tokens.

\section{Results}
\label{sec:results}

\subsection{Speed of the Final HRM in an Agentic Loop}

\begin{figure}[htbp]
\centering
\includegraphics[width=0.62\textwidth]{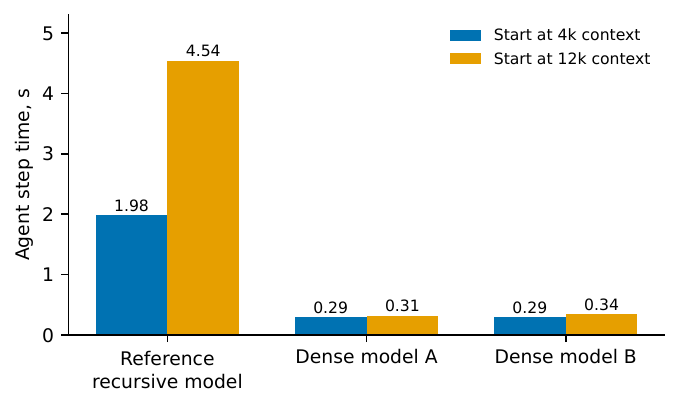}
\caption{Agent step time. A ready-made recursive model (HRM-Text-1B) and two dense ones (Qwen2.5-1.5B and Qwen3-1.7B). Time of one step of the agent cycle, in seconds, when starting from a context of 4k and 12k tokens. The recursive model is noticeably slower than the dense ones and slows down more on long contexts.}
\label{fig:agent}
\end{figure}

In an agentic loop, the final HRM-Text-1B model is 7--15 times slower than dense models. We evaluated three models using vLLM \cite{kwon2023vllm} on a single A100 GPU: HRM-Text-1B, Qwen2.5-1.5B, and Qwen3-1.7B. The tests included a single request, 8 parallel requests, and an 8-step agentic loop, where each step involves re-feeding an expanding context (starting with 4k or 12k tokens; Fig.~\ref{fig:agent}).

There are two reasons for this. HRM-Text-1B applies 128 consecutive layers to each token, and because of the bidirectional attention mechanism used for the prompt, prefix caching is disabled--meaning the entire context is recomputed at every step of the agent's operation. This gap widens as the context length increases; handling the same amount of traffic requires approximately five times more GPU resources.

\subsection{Layer Repetition and Simple Hierarchy Do Not Pay Off When Compared on the Basis of Equal Training Time}

At a small scale, we compared three ways of organizing a hierarchy. (a) \emph{Repeating layers across depth} (as in HRM) yields a slight gain when the number of tokens is held constant (approx.\ 2.4\%: 1.903 vs.\ 1.950 for the same model without recursion), but it makes training 2.5 times more expensive. When compared on the basis of equal training time (1.45 hours), the model without recursion performs better: 1.984 vs.\ 2.339. (b) \emph{A lightweight version of HRM}, using four passes per token, reaches parity with a dense transformer when the number of tokens is held constant (2.066 vs.\ 2.068), but it trains nearly twice as slowly; for equal training time, the result is 2.067 vs.\ 1.908. (c) \emph{A simple temporal block hierarchy}--where a ``slow'' module is updated every few tokens and its output is added to the representation--incurs almost no loss in training speed, but it also fails to improve quality: 1.957 vs.\ 1.908 for equal training time, and 2.102 vs.\ 2.068 for an equal number of tokens. Consequently, simply separating the hierarchy in the temporal dimension is insufficient: a ``fast'' layer that has access to the entire context has no need for a ``slow'' module. This leads to an information barrier (Section~\ref{sec:barrier}).

\subsection{First Version: The Slow Module Is Ignored}

\begin{figure}[htbp]
\centering
\includegraphics[width=0.7\textwidth]{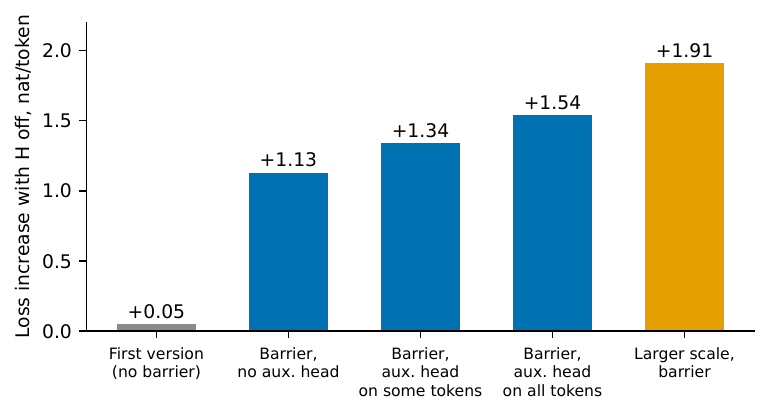}
\caption{Model dependence on $H$ (\hoff) for various configurations. The increase in loss--measured in nats per token--upon disabling the slow module during the evaluation phase is shown. In the initial version without a barrier, the model makes almost no use of $H$ ($+0.05$). With the addition of a barrier, this dependence becomes significant ($+1.13$ to $+1.54$), and it persists in the larger-scale model ($+1.91$).}
\label{fig:hoff}
\end{figure}

In the initial version of the clocked hierarchy, both levels had access to the full context. It achieved parity with the Transformer, but the slow module remained unused: disabling it resulted in changes in loss of $+0.000$, $+0.009$, and $+0.049$ nats across three variants (Fig.~\ref{fig:hoff}). The slow module had nothing to contribute because the fast level already had direct access to the entire context. This aligns with the observation that the slow module only carries a meaningful load when the fast path is deprived of long-range context. Furthermore, in this version, the gate parameters were subject to weight decay, which may have artificially suppressed their values.

\subsection{The Information Barrier Incorporates the Slow Module}
\label{sec:barrier}

\begin{figure}[htbp]
\centering
\includegraphics[width=0.62\textwidth]{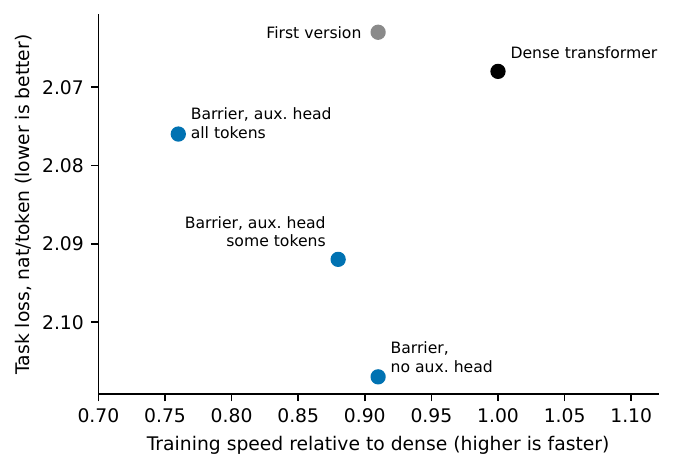}
\caption{Task performance and training speed at the small scale with an equal number of training tokens. Task loss (nats per token; lower is better) is plotted against training speed relative to the dense Transformer (higher is faster) for the dense baseline, the first version without a barrier, and the barrier variants with no auxiliary head, with the auxiliary head on some tokens, and with the auxiliary head on all tokens.}
\label{fig:quality}
\end{figure}

We restricted the second part of the fast-level layer to a local window and passed the signal from the first part exclusively through $H$ (Section~\ref{sec:two}). Results at a small scale, with an equal number of tokens, are shown in Fig.~\ref{fig:quality}.

Key observations:
\begin{itemize}
\item The barrier compels the model to utilize $H$. The \hoff{} metric increases from $+0.05$ (first version) to $+1.54$--$+1.71$ nats across six barrier variants with the full auxiliary head (different window sizes, clocking schemes, and sizes of $H$), and the largest gate value $\tanh(\alpha_\ell)$ over layers rises from 0.12 to 0.70--0.97. The learned gates grow, but gate magnitude alone does not show how strongly each layer relies on $H$.
\item The auxiliary head enhances the utilization of $H$. Without it, the \hoff{} drops to $+1.13$--$1.15$ nats ($+1.13$ with a window of 512 tokens and $+1.15$ with a window of 128; with the head on a quarter of the tokens it is $+1.34$, with the full head $+1.54$ in the window-512 family), and performance--measured at an equal number of tokens--declines by approximately 0.03 nats, while the training throughput rises from $0.76\times$ to $0.91\times$ of the dense model. Applying the head to a quarter of the tokens gives an intermediate point (about 0.015 nats worse than the full head, $0.88\times$). These trade-offs come from one run per variant and are comparable to the run-to-run noise.
\item The auxiliary head sees only $\Lpre$, yet its training loss is close to that of the final head: averaged over the last 10\% of training steps, it is 0.24 nats above the final loss at the small scale (3.04 vs.\ 2.80) and 0.23 nats above at 0.5B (2.48 vs.\ 2.25); with the head applied to a quarter of the tokens the gap is 0.31 nats. So $\Lpre$ alone comes within about 0.2 nats of the full model on the training loss, which should be kept in mind when interpreting \hoff{}. These are training losses on fresh batches (one epoch); we did not compute the validation loss of the auxiliary head.
\item Sparse clocking does not degrade performance. Updating $H$ at every token versus updating it according to a clock cycle yields results that differ only within the margin of noise, while the speed remains the same. We do not claim any speedup from the clocking mechanism.
\item Entropy-based adaptive clocking provided no gains and was subsequently abandoned.
\item \hoff{} as a function of distance: the contribution of $H$ increases with distance--$+0.44$, $+0.50$, and $+0.55$ bits per byte (bpb) across three consecutive intervals.
\item It remains significant even at short range, as the entire signal from the initial segment passes through $H$ and its read-out is conditioned on the current token; therefore, we interpret \hoff{} as an indicator of dependency rather than as evidence of long-term memory.
\end{itemize}

\subsection{0.5B Scale}
\label{sec:scale05}

\begin{figure}[htbp]
\centering
\includegraphics[width=0.7\textwidth]{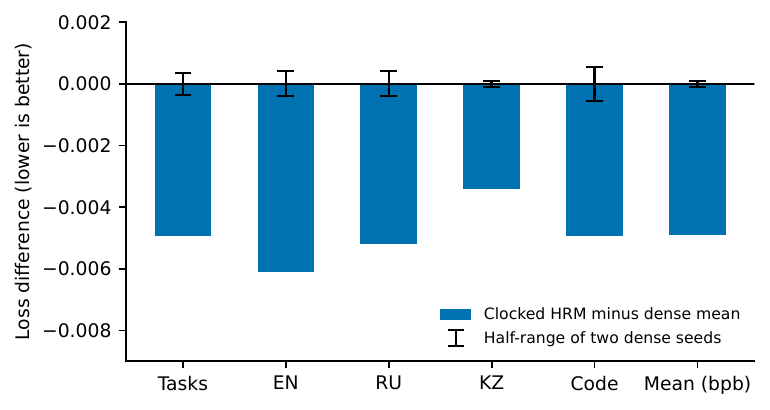}
\caption{Difference in loss between Clocked HRM and a dense transformer on a larger-scale model.}
\label{fig:scale}
\end{figure}

We compared a dense Transformer with the proposed architecture at 0.5B parameters (Clocked HRM: 550M parameters; dense: 523M, i.e., 5.1\% more in total and 6.1\% more without embeddings for Clocked HRM; hyperparameters in Tables~\ref{tab:arch} and~\ref{tab:hparams}), using an equal number of tokens (Fig.~\ref{fig:scale}).

For languages and code, the difference is approximately 0.7\% of the mean value (0.0049 out of 0.6983). This difference persists across all four datasets and at every checkpoint from step 1000 onwards. Re-running the dense model with a different initial seed changed the mean bpb by 0.0002 (0.03\%) and the task loss by 0.0007 nats. This is an indication rather than a significance test: the noise is estimated from a single pair of dense runs (one degree of freedom, so the 95\% confidence interval for the standard deviation spans a factor of roughly 70, from about 0.45 to 32 times the estimate), Clocked HRM was trained once, and the checkpoints of a single run, although consistent, are not independent evidence. We also did not train a dense model with a parameter count matched to Clocked HRM, so part of the difference may come from the additional parameters. At this scale, \hoff{} is $+1.91$ nats.

\begin{figure}[htbp]
\centering
\includegraphics[width=0.5\textwidth]{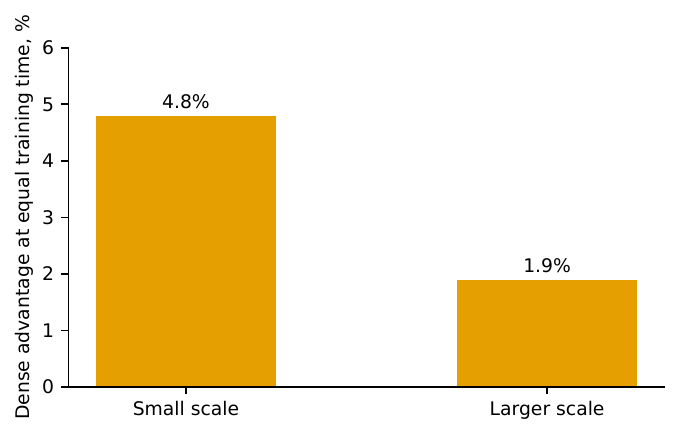}
\caption{Lag of Clocked HRM given equal training time. The advantage of a dense transformer (in percent) when trained for the same amount of time on a single GPU: 4.8\% at a small scale, and 1.9\% at a larger scale.}
\label{fig:time}
\end{figure}

Training proceeds at $0.87\times$ the speed of the dense model (approximately 13\% slower; at a smaller scale, it was $0.76\times$). Given an equal amount of training time, the dense model remains ahead--1.582 vs.\ 1.612 nats on the tasks (a difference of about 1.9\%)--whereas at the smaller scale, the gap is 4.8\% (1.908 vs.\ 1.999) (Fig.~\ref{fig:time}). Compared to the smaller scale, the sign of the difference--when measured against an equal number of tokens--has shifted from negative to positive; however, since the two scales also differ in terms of the number of tokens per parameter, we cannot draw any conclusions regarding a trend.

\subsection{Long Context}
\label{sec:longctx}

With a context four times longer--given an equal number of tokens--the dense model performed better (2.071 vs.\ 2.097 nats; Table~\ref{tab:long}). This performance gap persisted in the latter portions of the context (0.879 vs.\ 0.885 bpb), even though $H$ carries a substantial load (\hoff{} $+1.54$).

\begin{table}[htbp]
\caption{Long-context evaluation (4$\times$ the standard context length) with an equal number of training tokens. The dense model slightly outperforms Clocked HRM across all datasets. Clocked HRM achieves a training throughput of $0.81\times$ that of the dense model.}
\label{tab:long}
\centering
\setlength{\tabcolsep}{3pt}\small
\begin{tabular}{lcccccc}
\toprule
Model & Tasks, nats & KZ, bpb & RU, bpb & EN, bpb & Code, bpb & Speed \\
\midrule
Dense transformer & 2.071 & 0.728 & 0.801 & 1.271 & 0.709 & 80k tokens/s \\
Clocked HRM       & 2.097 & 0.732 & 0.806 & 1.280 & 0.717 & 65k tokens/s \\
\bottomrule
\end{tabular}
\end{table}

\subsection{Compatibility with Inference}
\label{sec:compat}

\paragraph{Causality.} To verify that step-by-step inference with a fixed-size state reproduces the computation performed over the entire sequence, we compared it against a cache-free calculation using 50 test cases in 32-bit floating-point (FP32) precision. The token selection matched across all 2,199 steps, with a maximum logit difference of $7 \times 10^{-5}$. In 16-bit brain floating point (BF16), discrepancies occurred only at steps where the top two tokens had nearly identical logit values--a phenomenon consistent with rounding behavior rather than state corruption.

\paragraph{Prefix caching.} Across 189 requests captured from agent-based dialogues, the cache hit rate reached 97.7\%. For a prompt of approximately 13.6k tokens, the time to the first token decreased from 133 ms to 68 ms (measured on an H200). Generations with and without the cache were identical for 171 out of the 189 requests; the remaining cases diverged only at points where the top tokens were nearly equal. If the recurrent module's state had been corrupted, the outputs would have diverged starting from the very first tokens.

\paragraph{Speed.}Speed was measured on one H100 80\,GB with vLLM, using an SFT checkpoint of Theia Eos (same architecture), a warmed-up server and prefix caching disabled. Every request had exactly 10{,}000 random input tokens and 128 output tokens; 32 requests were sent, at most eight at a time. A single request generates 445 tokens/s after its first token (2.25\,ms per step). With eight concurrent requests the server produces 970 output tokens/s in total, counted over the full time including input processing (4{,}096 output tokens in 4.22\,s over the 32 requests), and a request is decoded at a median of 183 tokens/s after its first token (about 120 tokens/s including input processing).

\subsection{External Benchmark Evaluation}
\label{sec:fullscale}

\paragraph{Full-scale model.} Theia Eos is a Clocked HRM with 1.22B parameters (Table~\ref{tab:arch}), trained from scratch in three stages on 72B tokens in total (Table~\ref{tab:stages}). Stage 1 uses 40B tokens of Kazakh, Russian, and English web text, permissively licensed code, and mathematics. Stage 2 uses 30B tokens of a similar mixture to which synthetic data generated with open-weight models are added (about 35\% of the tokens; the synthetic Kazakh text was generated with an Apache-2.0 licensed Kazakh model from ISSAI), and the learning rate is decayed. Stage 3 uses 2B tokens, 40\% of them from long documents, to extend the context length to 16{,}384 tokens. The tokenizer has a vocabulary of 131{,}072 tokens. The base model evaluated below is the final checkpoint of stage 3 (raw weights, 72B training tokens).

We assess the architectural advantage in the main body of the paper through controlled comparisons with a dense Transformer, using the same training data and an equal number of training tokens. The external benchmarks presented in this section serve a different purpose: they characterize the absolute performance of the trained full-scale model relative to its training token budget and do not establish the superiority of the architecture itself.

To contextualize the model's performance relative to other language models, we evaluated its base version (prior to instruction tuning) on standard benchmarks using the lm-evaluation-harness framework \cite{gao2024lmeval}: ARC \cite{clark2018arc}, HellaSwag \cite{zellers2019hellaswag}, MMLU \cite{hendrycks2021mmlu}, TruthfulQA \cite{lin2022truthfulqa}, WinoGrande \cite{sakaguchi2020winogrande}, GSM8K \cite{cobbe2021gsm8k}, PIQA \cite{bisk2020piqa}, and LAMBADA \cite{paperno2016lambada}. For the reference models Cerebras-GPT \cite{dey2023cerebras} and Pythia \cite{biderman2023pythia}, we report previously published results, whereas TinyLlama \cite{zhang2024tinyllama}, SmolLM2 \cite{allal2025smollm2}, and Qwen3 \cite{qwen2025qwen3} were evaluated using the same evaluation framework. The evaluation setup was validated against TinyLlama, with deviations from the published results not exceeding 0.7 points across six tasks.

\paragraph{Interpretation of benchmark results.} In terms of the average score on the Open LLM Leaderboard v1, our model Theia Eos (32.4) falls between Cerebras-GPT-1.3B (31.3; 26B training tokens) and Pythia-1B-deduped (32.8; 300B training tokens), achieving performance comparable to that of models trained on similar or substantially larger token budgets. The model performs particularly well on ARC-Challenge, achieving a score of 35.8 in the 25-shot setting and outperforming Cerebras-GPT-1.3B (26.3), Pythia-1B-deduped (29.1), Pythia-1.4B (31.5), and TinyLlama (34.1). Performance on ARC-Easy and PIQA is comparable to that of Pythia. Lower scores are observed on HellaSwag (46.3 compared with 49.6 for Pythia-1B), LAMBADA (38.9 compared with 56.2), and TruthfulQA. Performance on MMLU (23.5) and WinoGrande (51.2) is close to chance level, as is the case for all evaluated models trained on fewer than 300B tokens.

\begin{figure}[htbp]
\centering
\includegraphics[width=0.8\textwidth]{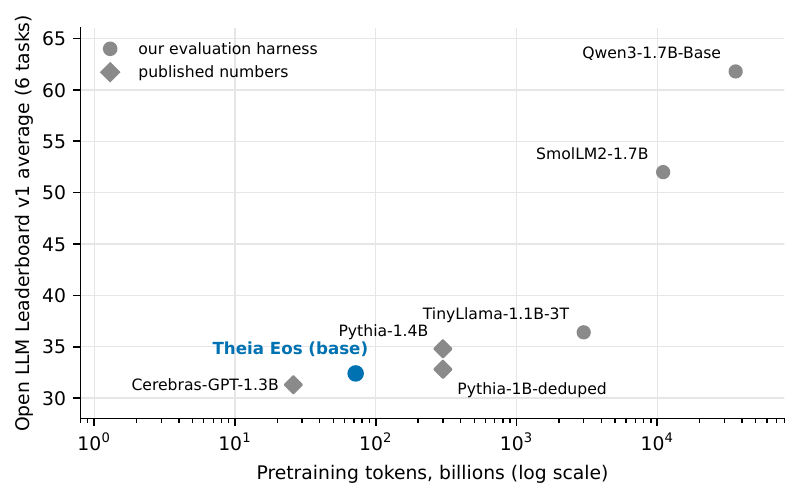}
\caption{Benchmark score versus training budget. Average score on the Open LLM Leaderboard v1 (six tasks) as a function of the number of pretraining tokens (logarithmic scale) for Theia Eos (base model) and open reference models. \emph{Circles} denote results obtained with our evaluation setup; \emph{diamonds} denote published numbers (Cerebras-GPT-1.3B and Pythia). The models differ in training data and tokenizers, so the plot shows score per training token and does not isolate the effect of the architecture.}
\label{fig:bench}
\end{figure}

More recent models, such as SmolLM2 (11T training tokens; 52.0) and Qwen3-1.7B-Base (36T training tokens; 61.8), substantially outperform our model. This performance gap is consistent with a more than 100-fold difference in training token budgets. In the plot of average benchmark score against the number of training tokens (Fig.~\ref{fig:bench}), our model follows the same general trend as Pythia and TinyLlama. However, this relationship should be interpreted with caution because the models differ in their training data and tokenizers.

On the Kazakh and Russian multiple-choice reading comprehension benchmarks (Belebele \cite{bandarkar2024belebele}), our model performs close to chance level (23.2 and 27.3, respectively), similarly to TinyLlama. Among the evaluated models, only Qwen3 achieves scores substantially above chance level (46.0 and 67.8, respectively).

\paragraph{Evaluation setup validation.} The vLLM implementation is consistent with the reference PyTorch implementation: the mean per-token difference in log probabilities is 0.014--0.015 nats, comparable to the difference observed between BF16 and FP32 within the reference implementation itself. Next-token predictions match in all 20 test cases. The correct application of the local attention window is also verified: removing the window leaves the loss unchanged before the window boundary but increases it by an average of 0.40 nats per token beyond that boundary. Disabling $H$ increases the loss on held-out documents by 1.9 nats per token for English, 2.2 for Russian, 2.3 for Kazakh, and 3.3 for code. These results indicate that the full-scale model remains dependent on $H$, consistent with the findings from the earlier controlled experiments.

\paragraph{Limitations of benchmark comparisons.} These comparisons do not isolate the contribution of the architecture: at this scale, no dense baseline of the same model size trained on identical data and an equal number of tokens is available, while the reference models differ in their training data, tokenizers, and training budgets. We therefore interpret these benchmark results as evidence that the architecture can be successfully trained to achieve meaningful performance at full scale, rather than as evidence of architectural superiority.

On the standard HumanEval code generation benchmark \cite{chen2021humaneval}, our model achieves a pass@1 score of 4.9\%, compared with the published score of 4.3\% for Pythia-1.4B. However, the result is sensitive to prompt formatting. When using the truncated prompt format adopted by BigCode, the model immediately generates an end-of-sequence token on 62 of the 164 tasks, resulting in a pass@1 score of 0.0\%, whereas the other evaluated models exhibit the opposite pattern. Benchmarks of agentic capabilities, including tool calling and clarification questions, are beyond the scope of this paper.

\section{Discussion}

\subsection{What the Results Show}

\paragraph{The barrier determines whether the hierarchy is functional.} Without visibility constraints, the fast-path layer gains direct access to the entire context, rendering $H$ unnecessary (\hoff{} $\approx 0$). Once the second component of the fast-path layer is deprived of long-range context, $H$ becomes essential (\hoff{} $+1.1$ to $+1.7$ nats at the small scale and $+1.9$ at 0.5B), and the learned gates grow. This aligns with research on hybrid architectures combining local attention and recurrence \cite{ren2025samba,de2024griffin}: the slow path only carries the computational burden when the fast path cannot access long-range context.

\paragraph{What \hoff{} measures--and what it does not.} Since the output of the first component reaches the second solely via $H$, disabling $H$ severs this entire channel, not just the long-range memory component. The read-out of $H$ is also conditioned on the current token representation, so disabling $H$ removes this direct channel in addition to the long-range memory. Consequently, the contribution of $H$ is already significant at short range ($+0.44$ bpb), with only a marginal increase to $+0.55$ as the distance grows. We interpret \hoff{} as a measure of the model's reliance on $H$, rather than as definitive proof of long-range memory. The training loss of the auxiliary head, which sees only $\Lpre$, is only about 0.2 nats above that of the final head (Section~\ref{sec:barrier}), which is a further reason not to read the large \hoff{} values as the size of the gain contributed by $H$. We observed no gains in the long-context regime (Section~\ref{sec:longctx}).

\paragraph{Quality and cost.} At a fixed number of tokens, performance is comparable (within the margin of noise) at smaller scales; at the 0.5B parameter count, we see a slight advantage in language and code tasks in a single comparison (with 5\% more parameters than the dense baseline), which remains consistent across all datasets and checkpoints of that run. When compared based on total training time, the dense model maintains a lead (by 1.9\% at the 0.5B scale), as our training throughput is $0.87\times$ that of the dense baseline. Part of this overhead stems from the implementation: the recurrent module's scan operation lacks a specialized kernel, and the auxiliary head introduces additional computation, whose cost relative to the rest of the network grows with the vocabulary size; we therefore do not extrapolate the throughput ratio to the full-scale model, which uses a larger vocabulary.

\paragraph{The role of the clock.} In small-scale experiments, updating $H$ at every token (as in Samba) and updating it at clock ticks produced indistinguishable quality and identical training throughput ($0.78\times$ relative to the dense model in both cases; these runs used a 128-token window); we therefore claim no speedup from clocked updates. This comparison was performed once at the small scale and was not repeated at 0.5B. By design, the clock provides well-defined update semantics at line, sentence, and (in the full-scale model) role and call boundaries; we did not test this in isolation, and an early run with updates at special tokens showed no measurable difference. The fixed-size recurrent state is compatible with prefix caching in vLLM (97.7\% hit rate on 189 requests captured from agent dialogues, Section~\ref{sec:compat}); this follows from the fixed-size state rather than from the clock, and would be expected for per-token updates as well.

\subsection{Limitations}
\label{sec:lim}

\paragraph{Scale.} Our results were obtained at two different scales. The sign of the effect shifts when moving from the small scale to the 0.5B parameter scale--a change that coincides with a variation in the number of tokens per parameter--so we make no definitive claims regarding trends across scales.

\paragraph{Replications.} For the 0.5B model, the noise level was estimated from a single pair of dense runs, and Clocked HRM was trained once to completion; a standard deviation estimated from one pair is highly uncertain, so the size of the 0.5B effect relative to noise is only indicative. A second Clocked HRM seed stopped at step 5{,}140 of 9{,}537 (about 1.35B of 2.5B tokens) and no checkpoint was kept. At an intermediate evaluation (step 5{,}000, 1.31B tokens), the two Clocked HRM seeds scored 0.7610 and 0.7631 on the language and code sets, against 0.7655 and 0.7650 for the two dense seeds, with parity on the tasks; the seed-to-seed spread of Clocked HRM (0.0021) was about four times that of the dense model (0.0005). With two seeds per model, we do not claim a significant difference.

\paragraph{Parameter count.} At 0.5B, Clocked HRM has 5.1\% more parameters than the dense baseline (550M vs.\ 523M; 6.1\% without embeddings), and at the small scale 5.5\% more (7.7\% without embeddings). We did not train a dense model with a matched parameter count, so the small advantage at equal tokens cannot be attributed to the architecture alone.

\paragraph{Learning rate.} Both architectures were trained with the same learning rate and schedule in the controlled experiments, and we did not tune the learning rate separately for each of them.

\paragraph{Auxiliary head and gates.} We report the training loss of the auxiliary head (Section~\ref{sec:barrier}) but did not compute its validation loss, i.e., the quality of $\Lpre$ alone on the held-out sets. We also did not measure the contribution of the injected term per layer (for example, the norm of $\tanh(\alpha_\ell)\mat{W}_\ell\vect{h}_t$ relative to the residual stream), so we cannot say which layers of $\Lpost$ rely on $H$ most.

\paragraph{Training time.} Given equal training time, the dense model outperforms our approach by 4.8\% at the small scale and by 1.9\% at the 0.5B scale.

\paragraph{Long context.} The hypothesis that our model would offer an advantage in long-context scenarios was not supported.

\paragraph{Base models.} We compared our model against a dense Transformer and variants based on our own architecture, though not against other hybrids (such as Samba or Griffin) given the same training budget.

\paragraph{Metrics.} Evaluation is based on bpb and task-specific loss; benchmarks for agentic capabilities (e.g., tool use, asking clarifying questions) are outside the scope of this paper.

\paragraph{Data and vocabulary.} Experiments were conducted using a smaller vocabulary than that of the final model, and on a data mixture that included task sets containing non-commercial components; the data of the full-scale model are described separately (Section~\ref{sec:fullscale}).

\paragraph{Generation speed.} The relative generation speed compared to a dense model is not measured in this work; the absolute speed is provided instead. The primary memory cost per request stems from the attention cache which grows linearly with the context length--rather than from the state of a ``slow'' module.

\paragraph{State.} The state $H$ is reset at document boundaries and persists only for the duration of a single request; while preserving state across sessions is technically feasible, the model was not trained for this.

\section{Conclusion}

We presented Clocked HRM, a hybrid architecture in which a full-attention stage and a mostly local-attention stage communicate through a slow, clocked recurrent module with a fixed-size state. The central finding is that this information barrier turns the slow module from an ignored component into a load-bearing one: disabling it increases the loss by 1.1--1.7 nats at the small scale and 1.9 nats at 0.5B, although this measures reliance on the module rather than long-range memory. At equal training tokens the architecture is on par with a dense Transformer at the small scale and slightly better on language and code in a single comparison at 0.5B (about 0.7\%, with 5\% more parameters). A trained 1.22B-parameter model decodes at hundreds of tokens per second on a single GPU and is compatible with prefix caching. Our next steps are to scale
the architecture, close the remaining throughput gap, and use the fixed-size state
to carry an agent’s context across sessions.

\bibliographystyle{splncs04_unsrt}
\bibliography{biblio}

@article{wang2025hrm,
  author  = {Wang, Guan and Li, Jin and Sun, Yuhao and Chen, Xing and Liu, Changling and Wu, Yue and Lu, Meng and Song, Sen and Abbasi Yadkori, Yasin},
  title   = {Hierarchical Reasoning Model},
  journal = {arXiv preprint arXiv:2506.21734},
  year    = {2025}
}

@article{wang2026hrmtext,
  author  = {Wang, Guan and Liu, Changling and Wang, Chenyu and Zhou, Cai and Sun, Yuhao and Wu, Yifei and Zhen, Shuai and Scimeca, Luca and Abbasi Yadkori, Yasin},
  title   = {{HRM-Text}: Efficient Pretraining Beyond Scaling},
  journal = {arXiv preprint arXiv:2605.20613},
  year    = {2026}
}

@article{hasson2008hierarchy,
  author  = {Hasson, Uri and Yang, Eunice and Vallines, Ignacio and Heeger, David J. and Rubin, Nava},
  title   = {A hierarchy of temporal receptive windows in human cortex},
  journal = {J. Neurosci.},
  volume  = {28},
  number  = {10},
  pages   = {2539--2550},
  year    = {2008}
}

@article{lerner2011topographic,
  author  = {Lerner, Yulia and Honey, Christopher J. and Silbert, Lauren J. and Hasson, Uri},
  title   = {Topographic mapping of a hierarchy of temporal receptive windows using a narrated story},
  journal = {J. Neurosci.},
  volume  = {31},
  number  = {8},
  pages   = {2906--2915},
  year    = {2011}
}

@article{murray2014hierarchy,
  author  = {Murray, John D. and others},
  title   = {A hierarchy of intrinsic timescales across primate cortex},
  journal = {Nat. Neurosci.},
  volume  = {17},
  number  = {12},
  pages   = {1661--1663},
  year    = {2014}
}

@inproceedings{ren2025samba,
  author    = {Ren, Liliang and Liu, Yang and Lu, Yadong and Shen, Yelong and Liang, Chen and Chen, Weizhu},
  title     = {Samba: Simple Hybrid State Space Models for Efficient Unlimited Context Language Modeling},
  booktitle = {International Conference on Learning Representations (ICLR)},
  year      = {2025},
  note      = {arXiv:2406.07522}
}

@article{de2024griffin,
  author  = {De, Soham and others},
  title   = {Griffin: Mixing Gated Linear Recurrences with Local Attention for Efficient Language Models},
  journal = {arXiv preprint arXiv:2402.19427},
  year    = {2024}
}

@inproceedings{dong2025hymba,
  author    = {Dong, Xin and others},
  title     = {Hymba: A Hybrid-head Architecture for Small Language Models},
  booktitle = {International Conference on Learning Representations (ICLR)},
  year      = {2025},
  note      = {arXiv:2411.13676}
}

@article{beltagy2020longformer,
  author  = {Beltagy, Iz and Peters, Matthew E. and Cohan, Arman},
  title   = {Longformer: The Long-Document Transformer},
  journal = {arXiv preprint arXiv:2004.05150},
  year    = {2020}
}

@inproceedings{koutnik2014clockwork,
  author    = {Koutn{\'\i}k, Jan and Greff, Klaus and Gomez, Faustino and Schmidhuber, J{\"u}rgen},
  title     = {A Clockwork {RNN}},
  booktitle = {Proceedings of the 31st International Conference on Machine Learning (ICML)},
  series    = {PMLR},
  volume    = {32},
  number    = {2},
  pages     = {1863--1871},
  year      = {2014},
  note      = {arXiv:1402.3511}
}

@article{wasmuht2018intrinsic,
  author  = {Wasmuht, Dante F. and Spaak, Eelke and Buschman, Timothy J. and Miller, Earl K. and Stokes, Mark G.},
  title   = {Intrinsic neuronal dynamics predict distinct functional roles during working memory},
  journal = {Nat. Commun.},
  volume  = {9},
  pages   = {3499},
  year    = {2018}
}

@article{cavanagh2018reconciling,
  author  = {Cavanagh, Sean E. and Towers, John P. and Wallis, Joni D. and Hunt, Laurence T. and Kennerley, Steven W.},
  title   = {Reconciling persistent and dynamic hypotheses of working memory coding in prefrontal cortex},
  journal = {Nat. Commun.},
  volume  = {9},
  pages   = {3498},
  year    = {2018}
}

@incollection{baddeley1974working,
  author    = {Baddeley, Alan D. and Hitch, Graham},
  title     = {Working memory},
  booktitle = {The Psychology of Learning and Motivation},
  editor    = {Bower, Gordon H.},
  volume    = {8},
  pages     = {47--89},
  publisher = {Academic Press},
  year      = {1974}
}

@article{baddeley2000episodic,
  author  = {Baddeley, Alan D.},
  title   = {The episodic buffer: a new component of working memory?},
  journal = {Trends Cogn. Sci.},
  volume  = {4},
  number  = {11},
  pages   = {417--423},
  year    = {2000}
}

@article{oreilly2006making,
  author  = {O'Reilly, Randall C. and Frank, Michael J.},
  title   = {Making working memory work: a computational model of learning in the prefrontal cortex and basal ganglia},
  journal = {Neural Comput.},
  volume  = {18},
  number  = {2},
  pages   = {283--328},
  year    = {2006}
}

@article{baldassano2017discovering,
  author  = {Baldassano, Christopher and Chen, Janice and Zadbood, Asieh and Pillow, Jonathan W. and Hasson, Uri and Norman, Kenneth A.},
  title   = {Discovering event structure in continuous narrative perception and memory},
  journal = {Neuron},
  volume  = {95},
  number  = {3},
  pages   = {709--721},
  year    = {2017}
}

@article{lisman2013thetagamma,
  author  = {Lisman, John E. and Jensen, Ole},
  title   = {The theta-gamma neural code},
  journal = {Neuron},
  volume  = {77},
  number  = {6},
  pages   = {1002--1016},
  year    = {2013}
}

@misc{gao2024lmeval,
  author       = {Gao, Leo and others},
  title        = {The Language Model Evaluation Harness ({lm-evaluation-harness}), v0.4.3},
  howpublished = {Zenodo},
  year         = {2024},
  doi          = {10.5281/zenodo.12608602}
}

@article{clark2018arc,
  author  = {Clark, Peter and others},
  title   = {Think you have Solved Question Answering? {T}ry {ARC}, the {AI2} Reasoning Challenge},
  journal = {arXiv preprint arXiv:1803.05457},
  year    = {2018}
}

@inproceedings{zellers2019hellaswag,
  author    = {Zellers, Rowan and Holtzman, Ari and Bisk, Yonatan and Farhadi, Ali and Choi, Yejin},
  title     = {{HellaSwag}: Can a Machine Really Finish Your Sentence?},
  booktitle = {Proceedings of the 57th Annual Meeting of the Association for Computational Linguistics (ACL)},
  year      = {2019},
  note      = {arXiv:1905.07830}
}

@inproceedings{hendrycks2021mmlu,
  author    = {Hendrycks, Dan and others},
  title     = {Measuring Massive Multitask Language Understanding},
  booktitle = {International Conference on Learning Representations (ICLR)},
  year      = {2021},
  note      = {arXiv:2009.03300}
}

@inproceedings{lin2022truthfulqa,
  author    = {Lin, Stephanie and Hilton, Jacob and Evans, Owain},
  title     = {{TruthfulQA}: Measuring How Models Mimic Human Falsehoods},
  booktitle = {Proceedings of the 60th Annual Meeting of the Association for Computational Linguistics (ACL)},
  year      = {2022},
  note      = {arXiv:2109.07958}
}

@inproceedings{sakaguchi2020winogrande,
  author    = {Sakaguchi, Keisuke and Le Bras, Ronan and Bhagavatula, Chandra and Choi, Yejin},
  title     = {{WinoGrande}: An Adversarial {W}inograd Schema Challenge at Scale},
  booktitle = {Proceedings of the AAAI Conference on Artificial Intelligence},
  year      = {2020},
  note      = {arXiv:1907.10641}
}

@article{cobbe2021gsm8k,
  author  = {Cobbe, Karl and others},
  title   = {Training Verifiers to Solve Math Word Problems},
  journal = {arXiv preprint arXiv:2110.14168},
  year    = {2021}
}

@inproceedings{bisk2020piqa,
  author    = {Bisk, Yonatan and Zellers, Rowan and Le Bras, Ronan and Gao, Jianfeng and Choi, Yejin},
  title     = {{PIQA}: Reasoning about Physical Commonsense in Natural Language},
  booktitle = {Proceedings of the AAAI Conference on Artificial Intelligence},
  year      = {2020},
  note      = {arXiv:1911.11641}
}

@inproceedings{paperno2016lambada,
  author    = {Paperno, Denis and others},
  title     = {The {LAMBADA} dataset: Word prediction requiring a broad discourse context},
  booktitle = {Proceedings of the 54th Annual Meeting of the Association for Computational Linguistics (ACL)},
  year      = {2016},
  note      = {arXiv:1606.06031}
}

@article{dey2023cerebras,
  author  = {Dey, Nolan and others},
  title   = {{Cerebras-GPT}: Open Compute-Optimal Language Models Trained on the Cerebras Wafer-Scale Cluster},
  journal = {arXiv preprint arXiv:2304.03208},
  year    = {2023}
}

@inproceedings{biderman2023pythia,
  author    = {Biderman, Stella and others},
  title     = {Pythia: A Suite for Analyzing Large Language Models Across Training and Scaling},
  booktitle = {Proceedings of the 40th International Conference on Machine Learning (ICML)},
  year      = {2023},
  note      = {arXiv:2304.01373}
}

@article{zhang2024tinyllama,
  author  = {Zhang, Peiyuan and others},
  title   = {{TinyLlama}: An Open-Source Small Language Model},
  journal = {arXiv preprint arXiv:2401.02385},
  year    = {2024}
}

@article{allal2025smollm2,
  author  = {Allal, Loubna Ben and others},
  title   = {{SmolLM2}: When Smol Goes Big --- Data-Centric Training of a Small Language Model},
  journal = {arXiv preprint arXiv:2502.02737},
  year    = {2025}
}

@article{qwen2025qwen3,
  author  = {{Qwen Team}},
  title   = {Qwen3 Technical Report},
  journal = {arXiv preprint arXiv:2505.09388},
  year    = {2025}
}

@inproceedings{bandarkar2024belebele,
  author    = {Bandarkar, Lucas and others},
  title     = {The {Belebele} Benchmark: a Parallel Reading Comprehension Dataset in 122 Language Variants},
  booktitle = {Proceedings of the 62nd Annual Meeting of the Association for Computational Linguistics (ACL)},
  year      = {2024},
  note      = {arXiv:2308.16884}
}

@article{kim2021strong,
  author  = {Kim, Robert and Sejnowski, Terrence J.},
  title   = {Strong inhibitory signaling underlies stable temporal dynamics and working memory in spiking neural networks},
  journal = {Nat. Neurosci.},
  volume  = {24},
  number  = {1},
  pages   = {129--139},
  year    = {2021},
  doi     = {10.1038/s41593-020-00753-w}
}

@article{gu2023mamba,
  author  = {Gu, Albert and Dao, Tri},
  title   = {Mamba: Linear-Time Sequence Modeling with Selective State Spaces},
  journal = {arXiv preprint arXiv:2312.00752},
  year    = {2023}
}

@inproceedings{dao2024transformers,
  author    = {Dao, Tri and Gu, Albert},
  title     = {Transformers are {SSM}s: Generalized Models and Efficient Algorithms Through Structured State Space Duality},
  booktitle = {International Conference on Machine Learning (ICML)},
  year      = {2024},
  note      = {arXiv:2405.21060}
}

@inproceedings{kwon2023vllm,
  author    = {Kwon, Woosuk and Li, Zhuohan and Zhuang, Siyuan and Sheng, Ying and Zheng, Lianmin and Yu, Cody Hao and Gonzalez, Joseph and Zhang, Hao and Stoica, Ion},
  title     = {Efficient Memory Management for Large Language Model Serving with {PagedAttention}},
  booktitle = {Proceedings of the 29th Symposium on Operating Systems Principles (SOSP)},
  year      = {2023},
  note      = {arXiv:2309.06180}
}

@article{chen2021humaneval,
  author  = {Chen, Mark and others},
  title   = {Evaluating Large Language Models Trained on Code},
  journal = {arXiv preprint arXiv:2107.03374},
  year    = {2021}
}

@inproceedings{zhang2019rmsnorm,
  author    = {Zhang, Biao and Sennrich, Rico},
  title     = {Root Mean Square Layer Normalization},
  booktitle = {Advances in Neural Information Processing Systems (NeurIPS)},
  year      = {2019},
  note      = {arXiv:1910.07467}
}

@inproceedings{didolkar2022tlb,
  title     = {Temporal Latent Bottleneck: Synthesis of Fast and Slow Processing Mechanisms in Sequence Learning},
  author    = {Didolkar, Aniket and Gupta, Kshitij and Goyal, Anirudh and Gundavarapu, Nitesh B. and Lamb, Alex and Ke, Nan Rosemary and Bengio, Yoshua},
  booktitle = {Advances in Neural Information Processing Systems},
  year      = {2022},
  note      = {arXiv:2205.14794}
}

@inproceedings{hutchins2022block,
  title     = {Block-Recurrent Transformers},
  author    = {Hutchins, DeLesley and Schlag, Imanol and Wu, Yuhuai and Dyer, Ethan and Neyshabur, Behnam},
  booktitle = {Advances in Neural Information Processing Systems},
  year      = {2022},
  note      = {arXiv:2203.07852}
}

@article{chung2016hierarchical,
  title   = {Hierarchical Multiscale Recurrent Neural Networks},
  author  = {Chung, Junyoung and Ahn, Sungjin and Bengio, Yoshua},
  journal = {arXiv preprint arXiv:1609.01704},
  year    = {2016}
}

\appendix
\section{Neurobiological Context: Further Details}
\label{app:neuro}

\paragraph{Within-area heterogeneity of neuronal timescales.} In the lateral prefrontal cortex of macaques, neurons with different intrinsic timescales play distinct functional roles. Neurons with shorter timescales contribute to the early stages of encoding and carry stimulus-related information shortly after stimulus onset, whereas neurons with longer timescales contribute more prominently during the delay period and support sustained information maintenance \cite{wasmuht2018intrinsic,cavanagh2018reconciling}. Such heterogeneity in neuronal timescales may support working memory by allowing neurons with longer timescales to maintain internal states, while neurons with shorter timescales facilitate rapid stimulus encoding \cite{kim2021strong}. In our architecture, the fast level processes each token, whereas the slow module maintains a compressed representation of the context. This architectural distinction is consistent with such a functional division of roles but is not directly validated by these neurobiological findings.

\paragraph{Working memory.} In the Baddeley and Hitch model, working memory comprises a central executive and subordinate storage systems \cite{baddeley1974working}. The episodic buffer integrates information from multiple sources into a limited-capacity storage system \cite{baddeley2000episodic}. The slow module, which maintains a compressed representation of the context within a fixed-size state, is functionally analogous to such a buffer.

\paragraph{Selective updating.} A computational model of the prefrontal cortex and basal ganglia suggests that working memory contents are selectively updated through gating mechanisms that determine when new information is incorporated and when existing representations are maintained \cite{oreilly2006making}. This provides a functional analogy to two components of our architecture: selective state updates in the slow module, occurring only at designated clock ticks and boundary tokens, and a learnable gate regulating how much of the slow module's output enters the fast path.

\paragraph{Event boundaries.} The brain segments continuous perceptual input into discrete events. Cortical areas at different levels of the hierarchy transition between stable activity patterns at event boundaries, with higher-order areas representing events over longer timescales \cite{baldassano2017discovering}. Boundary tokens (line breaks and, in the full-scale model, sentence and clause punctuation and role and tool-call markers) play a loosely similar role in our architecture, although they are defined by token type and not learned.

\paragraph{Nested neural oscillations.} The theta--gamma neural coding framework proposes that slower oscillations provide a temporal structure for faster neural processes \cite{lisman2013thetagamma}. We refer to this framework as a conceptual parallel to the temporal coordination of fast computations by the slow module.

\section{Hyperparameters}
\label{app:hparams}

\begin{table}[H]
\caption{Architecture of the Clocked HRM models and their dense baselines. ``Small'' and ``0.5B'' are the models of the controlled comparisons (Section~\ref{sec:results}); ``Theia Eos'' is the full-scale model (Section~\ref{sec:fullscale}).}
\label{tab:arch}
\centering\footnotesize
\setlength{\tabcolsep}{5pt}
\begin{tabular}{lccc}
\toprule
 & Small & 0.5B & Theia Eos \\
\midrule
Total parameters & 246.7M & 549.5M & 1.218B \\
\quad without embeddings & 179.6M & 465.7M & 983.6M \\
\quad in $H$ / in $\mat{W}_\ell$ & 6.6M / 6.3M & 10.2M / 16.4M & 19.8M / 35.3M \\
Dense baseline: parameters & 233.8M & 523.0M & --- \\
\quad without embeddings / layers & 166.7M / 12 & 439.1M / 20 & --- \\
Model width $d$ & 1024 & 1280 & 1792 \\
Vocabulary size $V$ & 32{,}768 & 32{,}768 & 131{,}072 \\
Layers in $\Lpre$ / $\Lpost$ & 6 / 6 & 10 / 10 & 11 / 11 \\
Attention heads (head dimension) & 8 (128) & 10 (128) & 14 (128) \\
Local window $w$ & 512 & 512 & 512 \\
Global-attention layers in $\Lpost$ & 1 (last) & 1 (last) & 1 (last) \\
MLP (SwiGLU hidden width) & 2816 & 3584 & 4864 \\
Position encoding & RoPE & RoPE & RoPE (Table~\ref{tab:stages}) \\
Slow module layers $J$ & 2 & 2 & 2 \\
State size $n$ / heads $m$ & 64 / 8 & 64 / 10 & 64 / 14 \\
Clock period $P$ & 4 & 4 & 4 \\
Clock event tokens\textsuperscript{a} & 18 & 18 & 14 \\
Initial gate value $\tanh(\alpha_\ell)$ & 0.1 & 0.1 & 0.1 \\
Embeddings tied with output layer & no & no & yes \\
\bottomrule
\end{tabular}\\[2pt]
{\footnotesize\textsuperscript{a}\,Number of token ids that trigger a state update. Controlled experiments: the separator token and the token variants of line breaks in the 32k vocabulary (18 ids in total). Theia Eos: role and tool-call tokens, sentence and clause punctuation (\texttt{. ! ? : ;}), and line breaks (14 ids in total).}
\end{table}

\begin{table}[H]
\caption{Training hyperparameters. In the controlled experiments the dense baseline and Clocked HRM share the training recipe, and the auxiliary head is applied to all tokens. For the small scale, the number of tokens is that of the equal-token comparison; the equal-time runs lasted 2 hours. Stage-wise values for Theia Eos are in Table~\ref{tab:stages}.}
\label{tab:hparams}
\centering\footnotesize
\setlength{\tabcolsep}{5pt}
\begin{tabular}{lccc}
\toprule
 & Small & 0.5B & Theia Eos \\
\midrule
Optimizer & Adam-atan2 & Adam-atan2 & Adam-atan2 \\
$\beta_1$, $\beta_2$ & 0.9, 0.95 & 0.9, 0.95 & 0.9, 0.95 \\
Learning-rate multiplier, gates & $10\times$ & $10\times$ & $10\times$ \\
Weight decay & 0.1\textsuperscript{a} & 0.1\textsuperscript{a} & 0.1\textsuperscript{a} \\
Gradient clipping & none & none & 1.0 \\
Sequence length & 2048 & 2048 & Table~\ref{tab:stages} \\
Batch size (tokens) & 98{,}304 & 262{,}144 & $2^{20}$ \\
Peak learning rate (constant) & $3\times10^{-4}$ & $3\times10^{-4}$ & Table~\ref{tab:stages} \\
Warmup steps & 500 & 500 & Table~\ref{tab:stages} \\
EMA decay & 0.999 & 0.999 & Table~\ref{tab:stages} \\
Auxiliary loss weight $\lambda$ & 0.3 & 0.3 & 0.3 \\
Numerical precision & bf16 & bf16 & bf16 \\

Training tokens & 0.41B & 2.5B & 72B (Table~\ref{tab:stages}) \\
Training time & 2\,h & 17.4\,h\textsuperscript{b} & Table~\ref{tab:stages} \\
Hardware & 1$\times$A100 & 1$\times$A100 & Table~\ref{tab:stages} \\
\bottomrule
\end{tabular}\\[2pt]
{\footnotesize\textsuperscript{a}\,Not applied to gate parameters and one-dimensional parameters (the small dense baseline was trained with weight decay on all parameters). \textsuperscript{b}\,Dense baseline: 15.2\,h.}
\end{table}

\begin{table}[H]
\caption{Training stages of Theia Eos. All stages use a batch of $2^{20}$ tokens and the same architecture; stage 3 changes only the sequence length and the RoPE base of the global-attention layers.}
\label{tab:stages}
\centering\footnotesize
\setlength{\tabcolsep}{5pt}
\begin{tabular}{lccc}
\toprule
 & Stage 1 & Stage 2 & Stage 3 \\
\midrule
Training tokens & 40B & 30B & 2B \\
Sequence length & 2048 & 2048 & 16{,}384 \\
Synthetic data (share of tokens) & 0 & 35\% & 20\% \\
Learning rate schedule & constant & cosine decay & cosine decay \\
Peak learning rate & $3\times10^{-4}$ & $3\times10^{-4}$ & $3\times10^{-5}$ \\
Warmup steps & 1000 & 100 & 50 \\
Final / peak learning rate & 1.0 & 0.1 & 0.33 \\
RoPE $\theta$ (global attention) & $10^4$ & $10^4$ & $2\times10^5$ \\
RoPE $\theta$ (local attention) & $10^4$ & $10^4$ & $10^4$ \\
Initialization & random & stage 1 (EMA) & stage 2 (raw) \\
EMA decay & 0.9999 & 0.9999 & none \\
Weights passed on / reported & EMA & raw & raw \\
Hardware & 6$\times$ H100 & 6$\times$ H100 & 4$\times$ H100 \\
Wall-clock time & 53\,h & 36\,h & 4.6\,h \\
\bottomrule
\end{tabular}
\end{table}
\end{document}